%% file: main.tex
\documentclass[10pt,twocolumn,letterpaper]{article}

\usepackage[margin=0.75in,columnsep=0.25in]{geometry}

\usepackage[numbers]{natbib}
\usepackage{xspace}
\usepackage{gensymb}
\usepackage{algorithm}
\usepackage{multirow}
\usepackage{algpseudocode}
\usepackage{amsmath}
\usepackage{amssymb}
\usepackage{bbm}
\usepackage{xcolor}
\usepackage{lipsum}
\usepackage{float}

\usepackage{adjustbox}

\usepackage{graphicx}   
\usepackage{amsfonts}   
\usepackage{booktabs}   
\usepackage{array}      
\usepackage{makecell}   
\usepackage{colortbl}   
\usepackage{stfloats}   
\usepackage{verbatim}   

\newcommand{\method}{FPGL\xspace}
\newcommand{\resp}[1]{{ #1}}

\newcommand{\vect}[1]{\mathbf{#1}}
\newcommand{\va}{\vect{a}}
\newcommand{\vb}{\vect{b}}
\newcommand{\vx}{\vect{x}}

\usepackage[switch]{lineno}

\usepackage[colorlinks,
            linkcolor=red!60!black,
            citecolor=blue!60!black,
            urlcolor=blue!60!black]{hyperref}
\hypersetup{pdftitle={FPGL: A Meta-Learned Implicit Neural Representation Framework for Medical Image Segmentation},
            pdfauthor={Kushal Vyas, Daniel Kim, Tucker Netherton, Ashok Veeraraghavan, Guha Balakrishnan}}

\begin{document}
\let\WriteBookmarks\relax
\def\floatpagepagefraction{1}
\def\textpagefraction{.001}

\twocolumn[{%
\begin{center}
{\LARGE\bfseries FPGL: A Meta-Learned Implicit Neural Representation Framework for Medical Image Segmentation\par}
\vspace{1.2em}
{\large
\mbox{Kushal Vyas$^{1,*}$}, \quad
\mbox{Daniel Kim$^{1}$}, \quad
\mbox{Tucker Netherton$^{2}$}, \\
\mbox{Ashok Veeraraghavan$^{1}$}, \quad
\mbox{Guha Balakrishnan$^{1,*}$}\par}
\vspace{0.8em}
{\small
$^{1}$Dept. of Electrical and Computer Engineering, Rice University, Houston, TX, USA\\
$^{2}$The University of Texas MD Anderson Cancer Center, Houston, TX, USA\\[0.3em]
\texttt{\{kvyas,dk77,vashok,guha\}@rice.edu}, \texttt{TNetherton@mdanderson.org}\par}
\end{center}
\vspace{0.6em}
\begin{center}
{\bfseries Abstract}
\end{center}
\vspace{-0.4em}
{\small
\ \resp{Modern state-of-the-art deep learning architectures for medical image segmentation rely strictly on feed-forward passes over dense pixel/voxel grids, which scale poorly to large signals.} Implicit neural representations (INRs) offer a lightweight, continuous alternative to raw grids, but are traditionally signal-specific and lack the semantic coherence needed for dataset-level predictive tasks. In this study, we introduce \method, a framework that adapts INRs for medical segmentation by meta-learning a shared initialization. By jointly fitting scans and segmentation maps across a training dataset, \method can segment novel subjects simply by fine-tuning on their raw test-time observations. We expand on our preliminary MICCAI study of this work in two key ways. First, we enable both first-order (Reptile) and second-order (MAML) meta-learning routines. Second, we introduce a generalized formulation that allows for segmentation from indirect measurements of a scan, such as tomographic projections \resp{and demonstrate several proofs-of-concept experiments across various forward and inverse tasks}. We evaluate \method on a well-aligned brain 2D/3D MRI dataset and a more heterogeneous abdominal 2D CT dataset. On the MRI data, \method matches U-Net baselines.
However, performance drops significantly on the CT dataset, revealing a sensitivity to spatial misalignments unexplored in our previous MRI-only study. Interestingly, performing CT segmentation directly from the scans and indirectly from sparse synthetic tomographic projections yields remarkably similar performance, suggesting that \method's current optimization design is not yet fully exploiting all details in a scan. \resp{We conduct additional studies and reveal key insights on the task- and optimizer-specific behavior of \method}. By outlining both its promise and its current limitations, this study establishes a strong foundation for advancing the exciting new field of INR-based medical image segmentation.
\par\vspace{0.6em}
\noindent\textbf{Keywords:} Implicit Neural Representations $\cdot$ Medical Image Segmentation $\cdot$ Meta-Learning\par}
\vspace{1.5em}
}]

\begingroup
\renewcommand{\thefootnote}{}%
\footnotetext{%
  \copyright~2026. This manuscript version is made available under the
  CC-BY-NC-ND 4.0 license
  \url{https://creativecommons.org/licenses/by-nc-nd/4.0/}.
  Accepted for publication in \emph{Medical Image Analysis}.
  The final published version is available at
  \url{https://doi.org/10.1016/j.media.2026.104316}.%
}
\endgroup

{\renewcommand{\thefootnote}{\fnsymbol{footnote}}%
\footnotetext[1]{Corresponding author.}}

\input{intro}
\input{background}
\input{related}

\input{methods}
\input{experiments}
\input{discussion}

\input{conclusion}

\bibliographystyle{plainnat}

\bibliography{refs}

\include{supplementary}

\end{document}

%% file: intro.tex
\section{Introduction}
\label{sec:intro}
Image segmentation is fundamental to most medical imaging workflows and analyses. State-of-the-art segmentation algorithms predominantly rely on deep learning architectures, such as convolutional U-Nets~\cite{butoi2023universeg,nnunet,myronenko20183d,ronneberger2015u} and Vision Transformers (ViTs)~\cite{dosovitskiy2021an,khan2025recent}. These models map an input image to a segmentation map via a single forward pass of complex nonlinear transformations. \resp{While these feed-forward architectures achieve high accuracy, they assume that inputs and outputs are represented by dense, regular pixel/voxel grids -- an assumption which does not scale well to large signals. Developing alternative frameworks that perform semantic inference without requiring discrete sample grids has been a relatively unexplored frontier that can advance lightweight medical imaging inference.}

\begin{figure}
	\centering
	\includegraphics[width=0.95\linewidth]{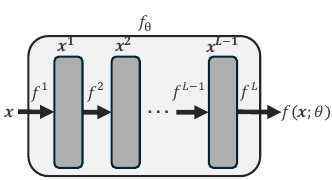}
	\caption{\textbf{Standard implicit neural representation (INR) design.} (a) An INR is typically implemented with a multilayer perceptron (MLP) that maps a coordinate $\vx$ to a signal value $f(\vx;\theta)$, where $\theta$ are the parameters of the network ($W^\ell$ and $\vb^\ell$ of all layers). Each layer $f^\ell(\cdot ; \theta^\ell)$ performs a nonlinear operation using activation function $\sigma(\cdot)$. $\sigma(\cdot)$ plays a crucial role in the INR's approximation capabilities, and different functions may be chosen per neuron/layer. }
	\label{fig:inr}
\end{figure}

Implicit neural representations (INRs) offer a compelling, grid-free alternative to model complex continuous signals. A standard INR uses a multilayer perceptron (MLP) to map a spatial coordinate $\vx \in \mathbb{R}^d$ to a signal value $I(\vx)$, iteratively optimizing its parameters to fit a single signal without relying on prior dataset priors. Because they compactly model signals independent of sampling resolution, INRs have shown promise in medical inverse problems such as denoising~\cite{strainer,wire}, super-resolution~\cite{wire}, accelerated MRI~\cite{inrfusion}, and sparse-view CT reconstruction~\cite{zang2021intratomo,naf}. However, standard INRs are highly signal-specific and sensitive to initialization; their learned features typically lack the structural or semantic coherence found in traditional architectures, limiting their utility for distribution-level tasks such as segmentation. Recent studies have bypassed this limitation by demonstrating that fitting an INR across \emph{multiple images simultaneously} from a shared initialization yields rich semantic structures. This shared prior allows the INR to rapidly adapt to unseen test images with far fewer gradient updates than random parameter initialization strategies~\cite{bauer2023spatial,dupont2022functa,tancik2021learned,vyas2026surprising,strainer} (see Fig.~\ref{fig:inr}).

Building on this insight, we present \method (\emph{Fit Pixels, Get Labels}), an INR framework for medical image segmentation. \method exploits the surprising discovery that an INR, when meta-optimized to jointly fit physical measurements and predict semantic labels across a training dataset, can accurately segment unseen test subjects \emph{by fine-tuning solely on their test-time measurements}. The framework accommodates various meta-learning algorithms (e.g., MAML~\cite{finn2017model} or Reptile~\cite{nichol2018first}) via a nested optimization procedure: an inner loop adapts the INR to measurement-mask pairs, while an outer meta-optimization updates the network's global initialization. At inference time, this robust initialization enables the INR to rapidly reconstruct the underlying scan and decode its segmentation mask without any label supervision. Furthermore, the framework supports the integration of a known \resp{differentiable} forward measurement model to \resp{permit segmentation directly from sparse or indirect observations, such as tomographic projections.}

\resp{We perform several proof-of-concept evaluations of this new INR-based segmentation paradigm, empirically demonstrating its strengths and weaknesses.} We evaluate \method on 2D and 3D segmentation tasks using the well-aligned OASIS MRI datasets~\cite{oasis1,oasis2} and the more heterogeneous \resp{2D} AbdomenCT-1K dataset~\cite{ma2021abdomenct}. First, we show that \method achieves performance comparable to widely used U-Net baselines~\cite{buda2019association,myronenko20183d} on the MRI datasets, while significantly outperforming the only existing INR-based segmentation algorithm, NISF~\cite{stolt2023nisf}. However, we find that baseline U-Nets substantially outperforms \method on the AbdomenCT-1K dataset, revealing the framework's current sensitivity to spatial misalignments and/or anatomical heterogeneity. \resp{We discuss theoretical reasons and show empirical ablations to study the underlying cause. Second, we provide a detailed analysis of \method's train-time complexity and training loss trajectories using Reptile and MAML meta-optimizers. We find that Reptile converges faster and more stably than MAML, and that unlike MAML, Reptile does not add extra memory overhead when adding more inner steps in the meta-learning routine (often needed to recover detail).} Because Reptile relies on finding a common parameter subspace across tasks, its success confirms that \method effectively forces INRs to share generalizable semantic features across images rather than treating them as isolated signals.  Third, we conduct a \resp{proof-of-concept} feasibility analysis demonstrating that \method can segment a 2D CT slice using a sparse set of synthetic projections. Interestingly, \method achieves remarkably similar segmentation performance from these sparse synthetic projections as it does directly from the fully reconstructed scans, suggesting a remaining gap in the method design in exploiting full image content. Fourth, principal component analysis (PCA) visualizations qualitatively confirm that \method's learned initial parameters encode a range of semantic features strongly aligned with ground truth segmentations.

This paper significantly extends our MICCAI 2025 study introducing MetaSeg~\cite{vyas2025fit}, which relied solely on MAML and evaluated a single curated MRI dataset. We rename our method to \method to avoid collision with identically named algorithms in the literature, and expand our methodology and empirical analysis in three key ways: (1) We generalize \method to accommodate first-order meta-learning procedures such as Reptile, demonstrating faster and more stable convergence than MAML, particularly for inverse imaging tasks; (2) We evaluate \method across both a curated MRI dataset and a heterogeneous CT dataset, explicitly highlighting the framework's current structural limitations; and (3) We \resp{conduct a proof-of-concept demonstration showing that \method can infer 2D CT segmentations directly from sparse synthetic sinograms.}

The remainder of this paper is organized as follows: Section~\ref{sec:background} provides a brief background on INRs, followed by a review of related work in Section~\ref{sec:related}. Section~\ref{sec:methods} details the proposed \method framework, and Section~\ref{sec:experiments} outlines our empirical evaluations. We discuss the implications of our results and provide conclusions in Section~\ref{sec:discussion}.

%% file: background.tex
\section{Background on INRs}
\label{sec:background}
Implicit neural representations (INRs) provide an elegant, continuous parameterization for encoding signals over a coordinate domain. Let a signal $I$ map a $d$-dimensional spatial coordinate \mbox{$\vx \in \Omega$} to a $D$-dimensional feature vector. A typical INR, $f(\cdot; \theta)$, approximates this signal using an $L$-layer multilayer perceptron (MLP) parameterized by \mbox{$\theta=\{\theta^1, \dots, \theta^L\}$} (see Fig.~\ref{fig:inr}). Let \mbox{$\vx^0 = \vx$}. Each layer $\ell$ computes an intermediate feature representation $\vx^{\ell} = f^\ell(\vx^{\ell-1}; \theta^\ell) = \sigma(W^{\ell}\vx^{\ell-1} + \vb^{\ell})$, where $\theta^\ell = \{W^{\ell}, \vb^{\ell}\}$ and $\sigma(\cdot)$ is a nonlinear activation function. For convenience, we can write $\vx^\ell$ as a direct function of the network's input: $\vx^\ell = f^{1:\ell}(\vx; \theta)$, where $f^{1:\ell}$ denotes the composition of the first $\ell$ layers.

The choice of activation function fundamentally dictates the network's capacity, spectral biases, and approximation capabilities, and can be customized per layer or even per neuron. Popular choices include the rectified linear unit (ReLU), sinusoids (SIREN)~\cite{siren}, and wavelets (WIRE)~\cite{wire}.
To accelerate fitting for larger signals, this standard single-MLP design is often augmented or replaced by multi-resolution hash-grid architectures~\cite{acorn,muller2022instant,miner}.

The INR parameters are optimized solely over observed information about the signal $I$ via a generalized loss function:
\begin{equation}
     \mathcal{L}(f, I) = \mathcal{L}_{\text{rec}}(f, I; \Omega_{\text{rec}}) +  \mathcal{L}_{\text{con}}(f; \Omega_{\text{con}}),
    \label{eq:nf_loss}
    \vspace{-0.25\baselineskip}
\end{equation}
where $\mathcal{L}_{\text{rec}}$ penalizes reconstruction error (e.g., mean squared error) over a coordinate set $\Omega_{\text{rec}}$, and $\mathcal{L}_{\text{con}}$ enforces optional differentiable constraints (e.g., smoothness regularizers or physical laws) over a coordinate set $\Omega_{\text{con}}$. At inference time, querying the coordinate domain through a forward pass of $f$ generates the signal values -- a highly parallelizable process that inherently supports random access and flexible rendering resolutions.

Though early precursors existed, INRs gained significant traction with DeepSDF~\cite{park2019deepsdf}, which modeled 3D shapes as continuous signed distance functions. They achieved mainstream prominence following their application in Neural Radiance Fields (NeRF)~\cite{mildenhall2021nerf} and the introduction of sinusoidal activations in SIREN~\cite{siren}. Since then, INRs have been extensively utilized for compact signal representation~\cite{bauer2023spatial,acorn,muller2022instant,miner,strumpler2022implicit,wurster2025amgsrn++,wurster2023adaptively,xie2023diner} and inverse problem solving~\cite{wire,sun2021coil,strainer,zang2021intratomo,naf}. Within medical imaging, INRs have proven effective for image registration~\cite{byra2023exploring,van2024deformable,wolterink2022implicit} and reconstruction tasks involving limited observations, such as sparse-view CT, accelerated MRI, and surgical video reconstruction~\cite{inrfusion,qian2026cmeta,sun2021coil,wang2022neural,zang2021intratomo,naf}.

%% file: related.tex
\section{Related Work}
\label{sec:related}
\subsection{Medical Image Segmentation}
Image segmentation is a fundamental and extensively studied problem in medical imaging. State-of-the-art (SOTA) solutions for CT and MRI workflows are predominantly deep learning-based, and have evolved to include encoder-decoder models, attention-based transformers, hybrid architectures, and foundation models.

\textbf{U-Nets and automated pipelines.}
U-Nets remain the most popular architecture due to their robust performance across a wide range of modalities~\cite{antonelli2022msd,nnunet,isensee2024nnunetRevisited,ronneberger2015u}. Recent literature highlights that SOTA benchmark performance often stems not from novel encoder-decoder variants, but from highly efficient, self-configuring pipelines (e.g., nnU-Net~\cite{nnunet}) that automate preprocessing, hyperparameter selection, and post-processing recipes.

\textbf{Vision Transformers.}
Vision Transformers (ViTs) replace traditional convolutions with self-attention mechanisms, treating 3D medical volumes as sequences of patches to learn long-range dependencies and capture global context~\cite{hatamizadeh2022swinunetrswintransformers}. However, 3D ViT architectures like Swin UNETR are notoriously data-hungry—requiring roughly 100M parameters—and are highly prone to overfitting on the limited datasets which are typical in medical imaging.

\textbf{Hybrid CNN--transformer designs.}
To leverage both local feature extraction and global context, recent SOTA increasingly favors hybrid architectures fusing CNNs and transformers. These range from simple ensembles to unified models like nnWNet~\cite{ZhounnWNet2025}, which integrates this hybrid approach directly into the nnU-Net framework for streamlined benchmarking.

\textbf{Lightweight approaches.}
Counter to the trend of massive scaling, there is significant interest in \emph{lightweight} segmentation models designed to minimize parameter counts and memory footprints without sacrificing accuracy. This shift is motivated by real-world deployment constraints, including strict VRAM limits, low inference latency requirements, and low-resource clinical settings. Representative efforts include architectural redesigns to prevent parameter bloat, such as PocketNet~\cite{pocketnet}, SegResNet \cite{myronenko20183d}, MobileUNETR~\cite{mobileunetr}, Med-NCA~\cite{mednca} and M3D-NCA~\cite{m3dnca} (which employ recently developed neural cellular automata) and standardized toolkits like MIST ~\cite{celaya2026pre} that offer efficient and highly customizable pipelines for training and inference.

\textbf{INRs.}
Aside from a few pioneering studies, INR-based medical image segmentation remains largely unexplored. IOSNet introduced a hybrid CNN encoder/INR head architecture for continuous organ segmentation fields~\cite{iosnet}. \resp{Along similar lines, extended works also include MORSE~\cite{morse}, I$^2$-Net~\cite{i2net}, and SwIPE~\cite{swipe}, all of which use a convolutional encoder to extract image-specific features and a subsequent INR-based decoder.} Neural Implicit Segmentation Functions (NISFs)~\cite{stolt2023nisf} advanced an INR-only approach capable of predicting both pixels and semantic labels. NISF conditions its INR on an additional latent vector representing semantic content, \resp{that is recovered using a two-step test time optimization}
alongside its INR parameters using reconstruction and regularization losses. In our preliminary study~\cite{vyas2025fit}, we introduced a simpler methodology that meta-learns INR parameters via MAML~\cite{finn2017model} to encode image-label correlations, entirely foregoing latent codes and complex regularizers. The current study significantly expands the generality of this approach by incorporating Reptile—a first-order meta-learning alternative to MAML—and demonstrating the capability to generate segmentation maps directly from sparse image observations.

\subsection{Meta-Learning}
Meta-learning, or ``learning to learn,'' is a paradigm that trains models across multiple tasks to rapidly acquire new skills from limited data. For neural networks, this approach is primarily used to discover an optimal parameter initialization capable of adapting to new tasks with only a few gradient steps. Popular optimization-based methods include Model-Agnostic Meta-Learning (MAML)~\cite{finn2017model}, Reptile~\cite{nichol2018first}, Meta-SGD~\cite{li2017meta}, and Latent Embedding Optimization (LEO)~\cite{rusu2018metalearning}. 

Because standard INRs are typically optimized independently for each signal from a random initialization, they fail to leverage distribution-level priors, and their resulting features lack cross-signal alignment. Meta-learning addresses this by discovering generalizable, controllable initializations. Early studies applied MAML and Reptile to meta-learn INR parameters across 3D shapes (MetaSDF)~\cite{sitzmann2020metasdf} and underlying image classes~\cite{tancik2021learned}, or combined them with network pruning to yield sparse representations~\cite{lee2021meta}. Functa~\cite{dupont2022functa}, Spatial Functa~\cite{bauer2023spatial}, and MedFuncta~\cite{friedrich2026medfuncta} extended this by treating images as compact, meta-learned INR feature modulations, enabling efficient processing for downstream tasks such as classification, generation, and data imputation. Alternatively, some frameworks train hypernetworks over a data distribution to directly predict the optimal initial parameters for a given signal~\cite{chen2022transformers,ipc}.

Methods such as STRAINER~\cite{strainer} and MetaSeg~\cite{vyas2025fit} (our MICCAI 2025 study) introduce an alternate paradigm utilizing a shared INR ``encoder'' alongside per-signal ``decoders.'' STRAINER showed that a shared encoder learns strong structural priors, accelerating the fitting of new signals and improving inverse imaging tasks such as denoising by allowing INR features to be transferred across signals. Extending this to semantic tasks, our initial MICCAI study established that jointly optimizing dual decoder heads -- one for images and one for segmentation masks -- via MAML yields a network capable of test-time segmentation purely via image-fitting. In this study, FPGL extends this concept to also accommodate first-order methods such as Reptile, and demonstrates the ability to segment directly from indirect observations (e.g., x-ray projections for CT).

%% file: methods.tex
\section{Methods}
\label{sec:methods}
\begin{figure*}[t]
    \centering
    \includegraphics[width=\linewidth]{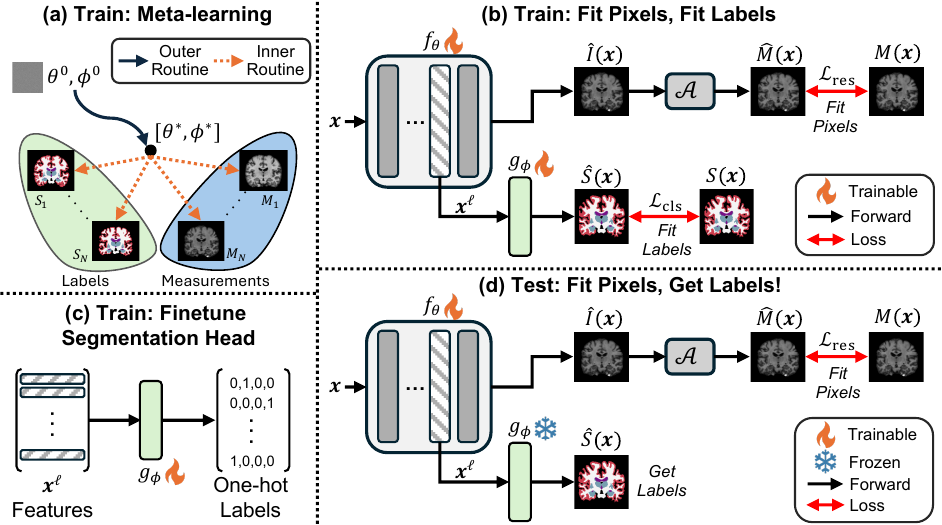}
    \caption{\textbf{Overview of \method.} (a,b) During training, we use a meta-learning procedure to learn optimal initial parameters $\theta^*, \phi^*$ for an INR consisting of a reconstruction network $f(\cdot;\theta)$ and shallow segmentation head $g(\cdot; \phi)$. We optimize all parameters over segmentation scans and measurements of patient scans encoded by forward observation model $\mathcal{A}$. Here, $\mathcal{A}$ is the identity function, meaning that measurements are the scans themselves. The segmentation head takes as input intermediate features $\vx^\ell$. (c) We further fine-tune the segmentation head on the converged $\vx^\ell$ features over the training dataset. (d) At test time, we iteratively fit optimally initialized $f(\cdot; \theta^*)$ to the pixels of an unseen test scan and predict per-pixel class labels $g(\vx^\ell; \phi^*)$.}
    \label{fig:method}
\end{figure*}

Let \mbox{$I_j: \Omega \rightarrow \mathbb{R}^{D}$} denote an image (e.g., an MRI or CT scan) for subject $j$, and let \mbox{$S_j: \Omega \rightarrow \{0,1\}^{C}$} denote its corresponding segmentation map. The coordinate domain is defined as \mbox{$\Omega \subset \mathbb{R}^{d}$} (where \mbox{$d=2$} for 2D images and \mbox{$d=3$} for 3D volumes), $D$ represents the number of image channels, and $C$ specifies the number of labeled classes.

In standard image segmentation, the objective is to predict a segmentation map $\hat{S}_j$ directly from the scan $I_j$. We formulate this as a special case of a more general problem: predicting $\hat{S}_j$ from a \emph{measurement} of the scan, defined as \mbox{$M_j = \mathcal{A}(I_j)$}, where $\mathcal{A}$ is a known differentiable forward operator. When $\mathcal{A}$ is the identity function, $M_j = I_j$, and we recover the standard segmentation setup. This generalized formulation naturally extends to cross-modality scenarios, such as segmenting a CT scan directly from a sparse set of x-ray measurements. We assume access to a training dataset \mbox{$\mathcal{D} = \{M_j, S_j\}_{j=1}^N$} comprising measurement-segmentation pairs for $N$ subjects within a domain of interest.

We propose the \method framework (see Fig.~\ref{fig:method}) to address this generalized setup. \method employs an INR architecture consisting of a reconstruction-based multilayer perceptron (MLP), $f(\cdot ; \theta)$, and a segmentation head, $g(\cdot ; \phi)$. During inference, given a new observation $M$, \method first adapts the parameters $\theta$ to generate a scan $\hat{I}$ consistent with $M$ using a reconstruction loss. Subsequently, for each spatial coordinate $\vx$, we pass the intermediate features \mbox{$\vx^\ell = f^{1:\ell}(\vx; \theta)$} from layer $\ell$ (see notation introduced in Sec.~\ref{sec:background}) to the segmentation head to predict class probabilities: $\hat{S}(\vx)=g(\vx^\ell; \phi)$. The core insight of this approach is ensuring that $\vx^\ell$ encodes rich semantic features after $f$ is fit to $M$. To achieve this, we meta-learn optimal initial parameters $(\theta^*, \phi^*)$, across paired measurements and their segmentation maps, such that fitting the INR to a novel measurement produces intermediate features precisely calibrated for the segmentation head. The remainder of this section details \method's architecture (Sec.~\ref{sec:fpgl_architecture}), training regimen (Sec.~\ref{sec:fpgl_train}), and inference process (Sec.~\ref{sec:fpgl_inference}).

\subsection{INR Architecture} 
\label{sec:fpgl_architecture}
Figure~\ref{fig:method}b illustrates the \method architecture. The network consists of an $L$-layer MLP $f(\cdot; \theta)$ that maps a spatial coordinate $\vx$ to a predicted scan value $\hat{I}(\vx)$, alongside a segmentation head $g(\cdot; \phi)$. This segmentation head maps the hidden features $\vx^{\ell}$ output by an intermediate layer $f^{\ell}$ of the main network to a per-pixel distribution over class labels. In our experiments, we set $L \in [5,7]$ and utilize the SIREN~\cite{sitzmann2020metasdf} activation function, as we found it to be the most robust choice across datasets. We make the segmentation head shallow, consisting of only one hidden layer and an output layer. We may choose any intermediate layer $\ell$ to provide features $\vx^{\ell}$ as inputs for $g$. In our experiments, we found that the penultimate layer's output ($L-1$ in Fig.~\ref{fig:inr}) works well for direct segmentation of a scan, while an earlier layer works better for CT segmentation from sparse x-ray projections. The overall INR design of \method is agnostic to the underlying signal resolution and easily accommodates higher-dimensional signals by simply adjusting the input coordinate dimension $d$.

This architecture builds upon insights from the INR literature, particularly STRAINER~\cite{strainer}, which demonstrates that sharing initial layers while jointly fitting multiple signals captures meaningful cross-correlations without requiring explicit regularizers. Because scans and their corresponding segmentation maps are highly correlated structurally, we hypothesize that sharing the initial INR layers is a highly effective mechanism for capturing this joint distribution. 

\subsection{FPGL Training} 
\label{sec:fpgl_train}
This section describes \method's strategy for learning optimal global parameters $(\theta^*, \phi^*)$ over $\mathcal{D}$, such that the \method network initialized with these parameters can readily reconstruct and segment novel scans from the same distribution. We employ a nested optimization procedure compatible with both MAML (second-order) and Reptile (first-order) meta-learning algorithms. After meta-learning the shared initialization, we perform a final fine-tuning phase on $\phi$ to ensure that the segmentation head accurately maps intermediate features $\vx^\ell$ of $f(\cdot;\theta^*)$ to the correct semantic labels.

\subsubsection{Meta-Learning}
\method uses a nested optimization framework consisting of \emph{inner} and \emph{outer} routines. We initialize the network with random parameter values $\theta^0$ and $\phi^0$. The outer routine performs $T_{\text{out}}$ gradient steps to guide the parameters toward a generalizable initialization. At each outer step $t$, we derive the gradients used to update $(\theta^{t},\phi^{t})$ from the converged results of the inner routine, which optimizes $f(\cdot; \theta^t)$ and $g(\cdot; \phi^t)$ for $T_{\text{in}}$ steps on a randomly sampled training pair $(M_j, S_j)$. After $T_{\text{out}}$ outer gradient descent steps, we obtain parameters $\theta^{T_{\text{out}}}$ and $\phi^{T_{\text{out}}}$.

The inner routine minimizes the joint objective:
\begin{equation}
\mathcal{L}_{\text{in}}(M_j, \hat{M}_j, S_j, \hat{S}_j) = \mathcal{L}_{\text{rec}}(M_j, \hat{M}_j) + \mathcal{L}_{\text{cls}}(S_j, \hat{S}_j),
\end{equation}
where $\mathcal{L}_{\text{rec}}$ is a reconstruction loss in the measurement space, and $\mathcal{L}_{\text{cls}}$ is a classification loss in the spatial domain. To compute these losses, we query $f$ over the set of sampled spatial coordinates $\Omega$ to generate the predicted image \mbox{$\hat{I} = \{f(\vx; \theta^t)\}_{\vx \in \Omega}$}. We then apply the forward operator to yield the predicted measurement \mbox{$\hat{M} = \mathcal{A}(\hat{I})$}, and run intermediate features through the segmentation head to obtain an estimated segmentation mask $\hat{S}$. We evaluate the reconstruction loss directly in the measurement space:
\begin{align}
\mathcal{L}_{\text{rec}}(M, \hat{M}) = || M - \hat{M} ||^2_2.
\end{align}
We evaluate the classification objective over $\Omega$ using:
\begin{equation}
\mathcal{L}_{\text{cls}}(S, \hat{S}) = \sum_{\vx \in \Omega} \mathcal{L}_{\text{focal}}(S(\vx,c), \hat{S}(\vx,c)),
\label{eq:focal}
\end{equation}
where $\mathcal{L}_{\text{focal}}$ is a focal loss~\cite{focal_loss} to account for likely heavy class imbalance across pixels:
\begin{equation}
\mathcal{L}_{\text{focal}}(\va,\vb) = \sum_{c=1}^C - \big( 1 - \vb(c) \big)^\gamma \cdot \delta_{\va(c)} \log \big(\vb(c) \big),
\end{equation}
using hyperparameter $\gamma$.

Let $(\theta^t_j, \phi^t_j)$ denote the converged parameters of the inner routine for subject $j$ at step $t$, and let $\mathcal{L}_{\text{in},j}$ denote the corresponding final loss value. The outer routine updates the global initial parameter values using either MAML or Reptile:

\textbf{MAML (Second Order):} In the outer step, we make a gradient descent update:
\begin{equation}
    \label{eq:l_outer_loss}
    [\theta^{t+1}, \phi^{t+1}] \leftarrow [\theta^{t}, \phi^{t}] - \beta \cdot  \nabla_{[\theta^{t}, \phi^{t}]}  \big{(}\mathcal{L}_{\text{in},j} \big{)}, 
\end{equation}
where $\nabla_{[\theta^{t}, \phi^{t}]}  \big{(}\mathcal{L}_{\text{in},j} \big{)}$ computes the gradients of the final loss output of the inner routine with respect to the initial parameter values \mbox{$(\theta^t, \phi^t)$}. Computing these gradients requires keeping the full (unrolled) computational graph of the inner routine in memory. To both avoid memory overhead and overfitting the gradient estimate to example $j$, we found that setting $T_{\text{in}}$ to a small value, e.g., $T_{\text{in}}=2$, works best.

\textbf{Reptile (First Order):} In the outer step, we make a gradient ascent update:
\begin{equation}
    \label{eq:l_outer_loss}
    [\theta^{t+1}, \phi^{t+1}] \leftarrow [\theta^{t}, \phi^{t}] + \beta \cdot [\theta^{t}_j - \theta^t, \phi^{t}_j - \phi^t]
\end{equation}
 
 where  $[\theta^t_j - \theta^t, \phi^t_j - \phi^t]$ computes the difference between the converged parameters ($\theta^t_j$, $\phi^t_j$) of the inner optimization and current parameters $(\theta^t, \phi^t)$. Because it is a first-order method, Reptile can support a higher number of inner iterations $T_{\text{in}}$ than MAML without incurring extra memory overhead, which may be useful to model complicated signals with delicate structures. We set \mbox{$T_{\text{in}} \in \{5,10\}$} in our experiments when using Reptile.

\subsubsection{Segmentation Head Optimization}

Meta-learning yields parameters ($\theta^{T_{\text{out}}},\phi^{T_{\text{out}}}$). We set the final initial parameter values of the reconstruction network as \mbox{$\theta^* = \theta^{T_{\text{out}}}$}. However, we further refine $\phi^{T_{\text{out}}}$ to ensure maximum accuracy during test-time inference. We independently fit $f$ to each subject's measurement $M_j$ for $T_{\text{fit}}$ iterations (mirroring the inference-time procedure) to extract intermediate features for all coordinates. This generates a static dataset of feature-label pairs over all subjects and coordinates: $\mathcal{D}_{\text{head}} = \{ (\vx^\ell_j, S_j(\vx)) \}_{\vx \in \Omega, j \in \{1,N\}}$. We then fine-tune $g$ using the standard classification loss, starting at $\phi = \phi^{T_{\text{out}}}$:
\begin{equation}
\mathcal{L}_{\text{seg}}(\mathcal{D}_{\text{head}}) = \sum_{\vx \in \Omega} \sum_{j=1}^N \mathcal{L}_{\text{focal}} \big( S_j(\vx), g(\vx^\ell_j;\phi) \big).
\end{equation}
Once converged, we freeze these final segmentation head parameters as $\phi^*$.

\subsection{FPGL Inference: Fit Pixels, Get Labels} 
\label{sec:fpgl_inference}
At inference time, \method requires no label supervision. Given an unseen measurement $M$, we initialize the INR with the learned parameters $(\theta^*,\phi^*)$, and fit $f$ to $M$ for $T_{\text{fit}}$ iterations using the reconstruction loss $\mathcal{L}_{\text{rec}}(M,\hat{M})$. Upon completion, we pass the intermediate features $\vx^\ell$ to the frozen segmentation head to yield label probabilities \mbox{$\hat{S}(\vx) = g(\vx^\ell; \phi^*)$}. We discretize the result via an argmax operation to produce the final predicted segmentation map.

%% file: experiments.tex
\section{Experiments and Results}
\label{sec:experiments}

\begin{table*}
    \centering
    \caption{\textbf{Overview of datasets and tasks studied in our experiments.} We use the Neurite OASIS-MRI (T1 MRI) and AbdomenCT-1K (CT) datasets. We consider: 2D brain MRI segmentation, 2D CT segmentation, 2D CT segmentation from sinogram measurements, and 3D brain MRI segmentation.}
    \label{tab:dataset_details}
    \begin{adjustbox}{width=\textwidth}
    \begin{tabular}{ccccc}
    \toprule
    Task & Dataset & Signal dimensions & Num. Classes & Train/Val/Test splits\\
    \midrule
    2D Brain MRI  & OASIS-MRI~\cite{oasis1,oasis2} & $192 \times 192$ & 5 classes (multi-region) & 214/100/100 \\
    2D Brain MRI  & OASIS-MRI~\cite{oasis1,oasis2} & $192 \times 192$ & 25 classes (multi-region, finegrained) & 214/100/100\\
    2D CT Image  & AbdomenCT-1K~\cite{ma2021abdomenct}& $256 \times 256$ & 3 classes (multi-organ) & 200/75/100\\
    2D CT Sinogram  & AbdomenCT-1K~\cite{ma2021abdomenct} & $256 \times 256$ & 2 classes (single organ) & 200/75/100 \\
    2D CT Sinogram  & AbdomenCT-1K~\cite{ma2021abdomenct} & $256 \times 256$ & 3 classes (multi organ) & 200/75/100 \\
    3D Brain MRI  & OASIS-MRI~\cite{oasis1,oasis2} & $80 \times 80 \times 100$ & 5 classes (multi-region) & 214/10/100 \\
    \bottomrule
    \end{tabular}
    \end{adjustbox}
\end{table*}

\subsection{Datasets and Baselines} 
We evaluated \method using brain MRI scans from the Neurite OASIS-MRI dataset~\cite{oasis1,oasis2} and abdominal CT scans from the AbdomenCT-1K dataset~\cite{ma2021abdomenct}. Neurite OASIS-MRI consists of 2D and 3D aligned T1 brain MRI scans selected from open-access OASIS-MRI datasets~\cite{openoasis}, while AbdomenCT-1K consists of large, diverse abdominal CT scans and their segmentations. We detail signal resolutions, number of classes, and dataset splits in Table~\ref{tab:dataset_details}. We padded and resized all images, maintaining aspect ratios, and intensity-normalized their values to $[0, 1]$. 

For brain MRI segmentation, we evaluated 2D and 3D tasks. For the 2D task, we considered both a coarse-grained 5-class setup and a fine-grained 25-class setup (both including background) at their native 192 × 192 resolution. For the 3D task, we downsampled volumes by a factor of 2, resulting in a grid size of 80 × 80 × 100.

For 2D abdominal CT segmentation, we explored two scenarios: (1) estimating segmentation labels directly from the CT image, and (2) estimating segmentation labels (and recovering the latent CT scan) from a sparse-projection synthetic sinogram. For all CT experiments, we resampled AbdomenCT-1K volumes to 0.5 × 0.5 × 0.5 mm. For 2-class experiments (background and liver), we selected the slice with the largest liver area. For 3-class experiments, we selected the slice maximizing the product of the liver and kidney areas. We pad and resize all slices to $256 \times 256$, preserving aspect ratio. We generated sinogram projections from each reconstructed 2D CT image using a differentiable Radon transform implemented in PyTorch. For each reconstructed CT image, we extracted 20, 80, and 180 projections uniformly distributed over $[0\degree, 180\degree)$. We obtained each projection by sampling the reconstructed image rotated by a given angle and summing the sampled pixels along one of the axes.

We benchmarked \method against widely adopted U-Net architectures~\cite{ronneberger2015u}: the 2D U-Net variant by Buda et al.~\cite{buda2019association} from PyTorch Hub~\cite{pytorch},  3D SegResNet~\cite{myronenko20183d} from MONAI~\cite{monai}, {and modern baselines such as the nnU-Net~\cite{nnunet}}. \resp{Furthermore, we also include nnU-Net baselines with the same number of parameters as \method obtained by proportionally reducing the number of channels per layer.} We also compare against a recent INR-based 3D segmentation model NISF~\cite{stolt2023nisf}, \resp{the only other principled INR segmentation baseline, relying on regularization-based test-time optimization}. Because \method is an MLP-based INR, it lacks the inherent translational \resp{equivariance} of CNNs. Therefore, we assumed pre-registered images/volumes and applied no data augmentations when training \method. To ensure fair comparisons, we evaluated two versions of each U-Net baseline: one without data augmentation (matching \method) and one with standard augmentation. We trained all baselines to convergence using a combined Dice~\cite{dice1945measures} and Focal loss~\cite{focal_loss}.

\begin{table*}[t]
    \centering
    \caption{\textbf{Quantitative performance of \method and baseline models on 2D and 3D Brain MRI segmentation tasks.} We report Generalized Dice Score Coefficient (GDSC), \resp{HD95 (95th percentile of Hausdorff distance in pixels/voxels),} and number of parameters.} 
    \label{tab:results_main}
    \begin{tabular}{cccccc}
    \toprule
        Task & \# Classes & Model & GDSC $\uparrow$ & HD95 $\downarrow$ & \# Parameters  \\
    \midrule
        \multirow{9}{*}{2D Brain MRI} & \multirow{5}{*}{5} & U-Net~\cite{buda2019association} & $0.96 \pm 0.01$ & \resp{$1.2 \pm 0.17$} & 7.7M\\
        & & U-Net~\cite{buda2019association} (no augment) & $0.95 \pm 0.01$ & \resp{$1.19 \pm 0.14$}  & 7.7M\\
         &  & \resp{nn-Unet~\cite{nnunet}} & \resp{$0.96 \pm 0.01$} & \resp{$1.10 \pm 0.34$}  & \resp{20.6M}\\
         &  & \resp{nn-Unet~\cite{nnunet} (Parameter matched)} & \resp{$0.96 \pm 0.01$} & \resp{$1.10 \pm 0.25$}  & \resp{82K}\\
        & & \method (MAML) & $0.92 \pm 0.01$ & \resp{$2.19 \pm 1.47$}  & 83K\\
        & & \method (Reptile) & $0.93 \pm 0.01$ &  \resp{$1.71 \pm 0.77$}  & 83K\\
        \cmidrule{2-6}
         & \multirow{5}{*}{25} & U-Net~\cite{buda2019association} & $0.84 \pm 0.10$ & \resp{$5.83 \pm 2.89$}  & 7.7M\\
         & & U-Net~\cite{buda2019association} (no augment) & $0.89 \pm 0.03$ & \resp{$2.42 \pm 0.42$}  & 7.7M\\
         &  & \resp{nn-Unet~\cite{nnunet}} & \resp{$0.88 \pm 0.11$} & \resp{$2.37 \pm 5.65$}  & \resp{20.6M}\\
         &  & \resp{nn-Unet~\cite{nnunet} (Parameter matched)} & \resp{$0.89 \pm 0.09$} & \resp{$2.27 \pm 4.46$}  & \resp{1.06M}\\
        & & \method (MAML) & $0.86 \pm 0.03$ & \resp{$2.39 \pm 0.96$}  & 1.06M\\
        & & \method (Reptile) & $0.85 \pm 0.04$ & \resp{$2.34 \pm 0.83$}  & 1.06M\\
    \midrule
    \multirow{5}{*}{3D Brain MRI} & \multirow{5}{*}{5} & SegResNet~\cite{myronenko20183d} (no augment) & $0.95 \pm 0.01$ & \resp{$1.00 \pm 0.03$} & 4.7M\\
    &  & \resp{nn-Unet~\cite{nnunet}} & \resp{$0.97 \pm 0.01$} & \resp{$0.94 \pm 0.09$}  & \resp{16.6M}\\
        & & NISF~\cite{stolt2023nisf} & $0.81 \pm 0.01$ & \resp{$10.03 \pm 0.29$}  & 293K\\
        &  & \resp{nn-Unet~\cite{nnunet} (Parameter matched)} & \resp{$0.97 \pm 0.01$} & \resp{$0.97 \pm 0.07$}  & \resp{331K}\\
        & & \method (MAML) & $0.91 \pm 0.01$ & \resp{$1.13 \pm 0.09$}  & 330K\\
        & & \resp{\method (Reptile)} & \resp{$0.91 \pm 0.01$} & \resp{$1.09 \pm 0.05$}  & \resp{330K}\\
        & & \resp{\method (Reptile, $T_{\text{fit}}=300$)} & \resp{$0.92 \pm 0.01$} & \resp{$1.07 \pm 0.06$}  & \resp{330K}\\
    \bottomrule
    \end{tabular}
    
\end{table*}

\begin{figure*}[t]
    \centering
    \includegraphics[width=\textwidth]{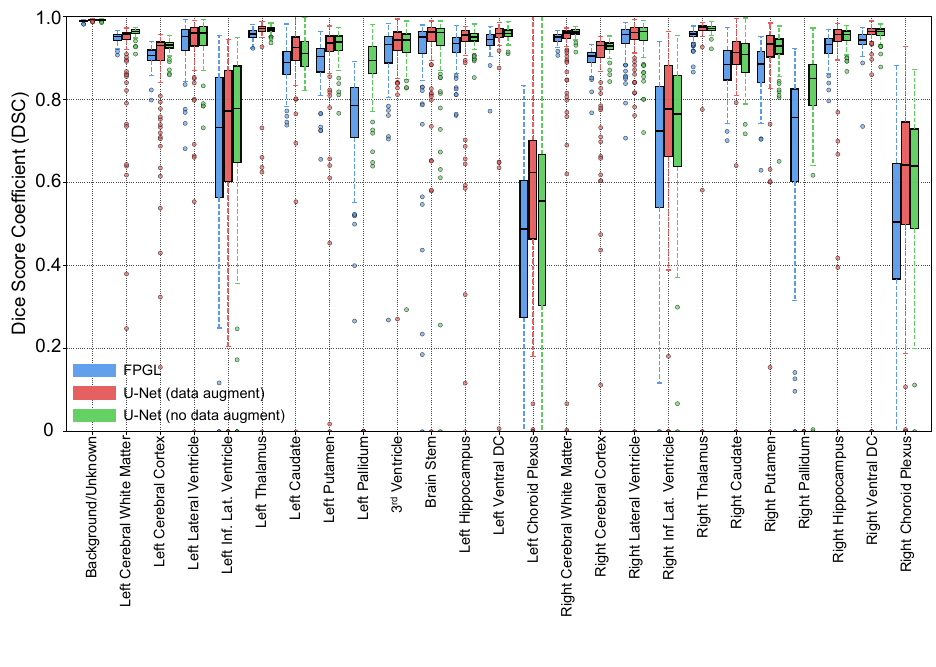}
    \vspace{-1cm}
    \caption{\textbf{Per-class Dice Score Coefficient (DSC) distributions for models on the 2D OASIS-MRI 25-class segmentation task.} \method demonstrates similar class-wise segmentation performance to a baseline U-Net model~\cite{buda2019association} with and without data augmentation. For large regions such as the left and right cerebral cortex, white matter, and lateral ventricles, \method and U-Nets achieve high dice scores with tighter standard deviations. \method and baseline U-Nets show relatively poor segmentation performance on smaller and delicate structures, such as Inf. Lateral Ventricles and Choroid Plexus. The U-Net trained with data augmentation completely misses the Left/Right Pallidum. See Table~\ref{tab:results_main} for aggregate scores across all structures.}
    \label{fig:oasis25dice}
\end{figure*}

\subsection{\method Architecture and Hyperparameters}
We used the SIREN activation function~\cite{siren} ($\omega=30$) and standard random uniform parameter initialization for all \method INRs. We configured network sizes (layers $L$ and hidden units per layer) per task:
\begin{itemize}
\item 2D Brain MRI (5-class): $L=6$, 128 hidden units.
\item 2D Brain MRI (25-class): $L=5$, 512 hidden units.
\item 2D CT Image: $L=5$, 128 hidden units.
\item 3D Brain MRI: $L=6$, 256 hidden units.
\item 2D CT Sinogram: $L=7$, 256 hidden units.
\end{itemize}

\resp{SIREN INRs with $\omega=30$ have been thoroughly validated in the INR literature~\cite{siren,strainer} across 2D and 3D natural scenes, continuous medical volumes, and signed distance fields, and demonstrating sufficient spectral capacity to represent complex high frequency details. Furthermore, keeping $\omega$ fixed reduces the optimization complexity in the subsequent meta learning step.}

During meta-learning, we optimized using the Adam optimizer with a learning rate of $10^{-4}$. We set inner loop steps $T_{\text{in}}=2$ for MAML and $T_{\text{in}}=5$ for Reptile (increased to $T_{\text{in}}=10$ for inverse CT reconstruction). We validated the model every $T_{\text{out}}=50$ meta-steps. At inference time, we iteratively fit unseen test signals for $T_{\text{fit}}=100$ steps. 

We designed the segmentation head $g(\cdot; \phi)$ as a shallow network: a single hidden layer (matching the INR's width) with a LeakyReLU activation (\resp{a conventional choice for classification heads}) with negative slope of $0.01$, followed by a linear projection layer matching the output class dimensionality.

We also set the optimal feature extraction layer $\ell$ in an application-specific manner: penultimate features ($\vx^{L-1}$) yielded the best performance for standard image-based segmentation, while early features ($\vx^2$) excelled for sinogram-based CT segmentation. We provide detailed ablations on this dynamic in Sec.~\ref{sec:ablations}.

Finally, we set $\gamma$ for the focal loss as follows: $\gamma=1,2$ for 2D Brain MRI 5 and 24 class segmentation respectively, $\gamma=3$ for 3D Brain MRI segmentation, $\gamma=2$ for 2D CT image segmentation and $\gamma=2, 1$ for inverse CT segmentation for 2 classes and 3 classes, respectively.

\subsection{Evaluation Metrics}
We evaluate segmentation prediction performance using per-class Dice Score Coefficient (DSC)~\cite{dice1945measures}, which ranges between $0$ for worst accuracy, and $1$ for perfect accuracy. We report aggregate DSC across classes using Generalized Dice Score Coefficient (GDSC)~\cite{gendice}, which inversely weighs the DSC of each class by its average size to emphasize small structures. Specifically, we compute GDSC using the ``simple'' weighting scheme from TorchMetrics~\cite{torchmetrics}. \resp{We also report the 95th percentile of Hausdorff distance, $\text{HD95}$, in pixel/voxel units using the Monai~\cite{monai} package.} Finally, we report the number of parameters required by each model, and peak signal-to-noise ratio (PSNR) to quantify \method's signal fitting accuracy.

\begin{figure*}
    \centering
    \includegraphics[width=\linewidth]{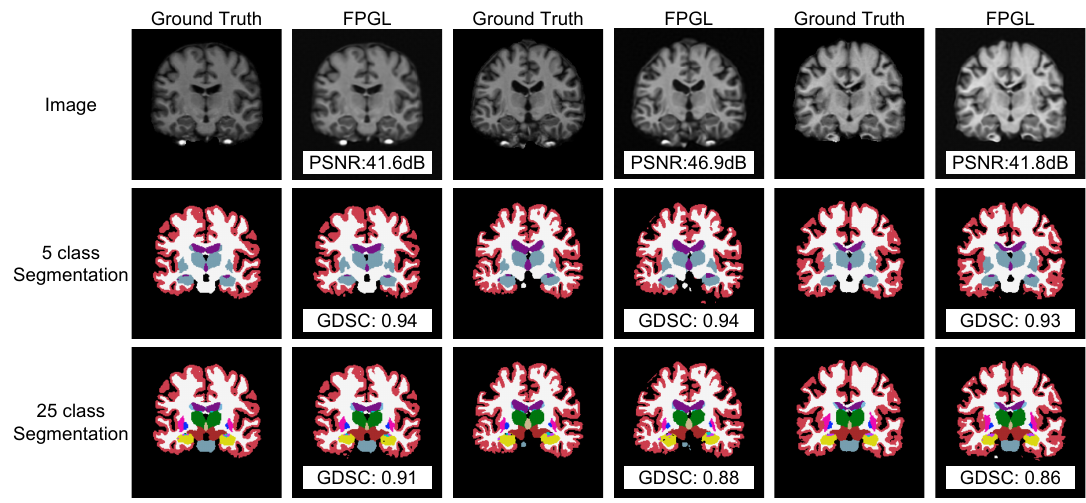}
    \caption{\textbf{Sample qualitative test results of \method on 2D brain MRI (5-class and 25-class) segmentation tasks using the OASIS-MRI dataset.} We show ground truth scans and segmentation maps (1st, 3rd, 5th columns) along with \method outputs (2nd, 4th, 6th columns). We annotate the following major brain structures in different colors: gray matter (red), ventricles (purple), brain stem (gray), hippocampus (yellow). We also color a few smaller structures: pallidum (blue), caudate (magenta spot over hippocampus). We report Generalized Dice Score Coefficient (GDSC) values in text. See Table~\ref{tab:results_main} for full numerical results.}
    \label{fig:qualitative_oasismri}
\end{figure*}

\begin{figure}
    \centering
    \includegraphics[width=\linewidth]{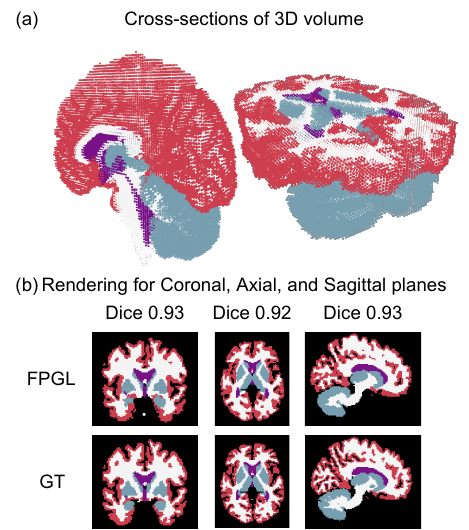}
    \caption{\textbf{Sample test 3D brain MRI segmentation result of \method on the OASIS dataset.} \method is capable of accurately segmenting 3D MRI volumes. (a) shows cross sections of one learned volume, (b) shows commonly used coronal, axial, and sagittal cross-section planes, with high agreement (DSC of 0.93) with ground truth. See Table~\ref{tab:results_main} for full numerical results.}
    \label{fig:mri3d}
\end{figure}

\begin{figure}
    \centering
    \includegraphics[width=\linewidth]{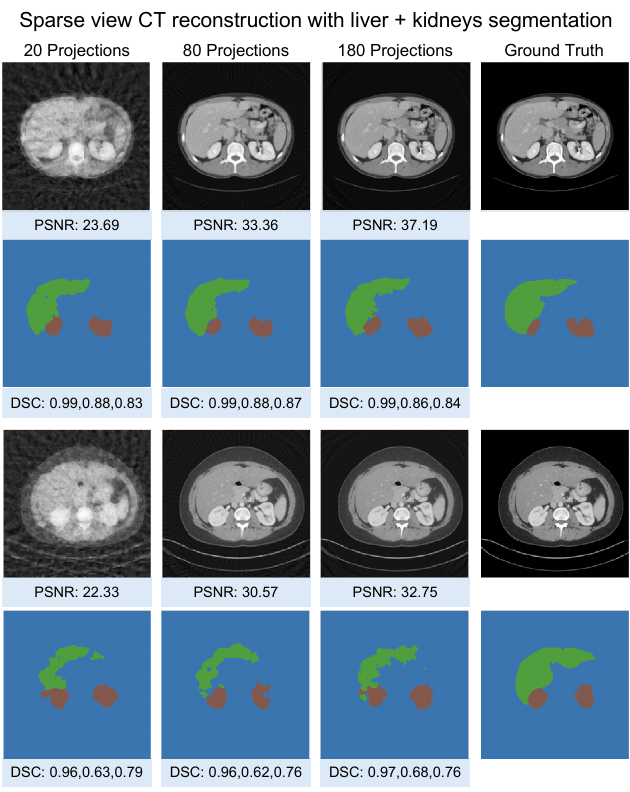}
    \caption{\textbf{Sample qualitative test results of \method on inverse CT reconstruction and 3-class segmentation using the AbdomenCT-1K~\cite{ma2021abdomenct} dataset.} We show \method's qualitative CT segmentation performance on background, liver, and kidney segmentation (DSC order in figure) when fitting a sinogram across $20,80,180$ projections, showing both strong and poor segmentation results. } 
    \label{fig:sparsect}
\end{figure}

\begin{figure*}
    \centering
    \includegraphics[width=\linewidth]{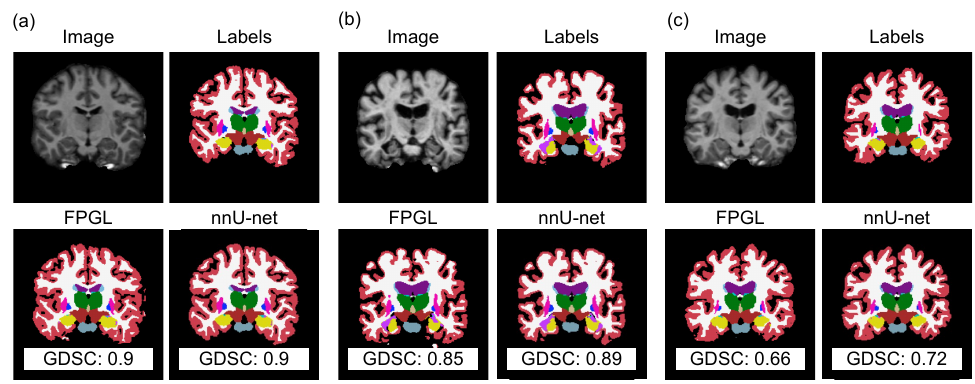}
    \caption{\resp{\textbf{Dice score trends across the OASIS MRI test set comparing \method and nnU-Net.} We show the best (a) to worst (c) qualitative visualization between \method and nnU-Net outputs for OASIS MRI 25 class segmentation. Both, \method and nnU-Net achieve high GDSC of $0.9$ with high alignment with ground truth segmentation maps. Results in (b) and (c) indicate a transition from small-scale misclassifications to subtle geometric misclassifications along region boundaries. }}
    \label{fig:qualtiative_25class}
\end{figure*}

\subsection{2D \& 3D Brain MRI Segmentation}
As shown in Table~\ref{tab:results_main}, \method demonstrates highly competitive performance on 2D brain MRI segmentation. For both the 5 and 25 class cases, \method achieves similar GDSC and HD95 scores to the baseline U-Nets using either Reptile or MAML optimization routines. \resp{Interestingly, both \method and parameter-matched nnU-Nets manage to achieve similar GDSC and HD95 scores to the parameter-heavy U-Nets using roughly $90\%$ fewer parameters, suggesting that lightweight models are sufficient for this dataset.}

Fig.~\ref{fig:oasis25dice} breaks down the DSC distributions per class for the 25-class task. All methods excel on large structures (e.g., White Matter) while struggling with smaller, heterogeneous structures (e.g., Inf. Lat. Ventricles and Choroid Plexus). We provide qualitative visualizations for both variants in Fig.~\ref{fig:qualitative_oasismri} \resp{and a qualitative comparison of the best-to-worst segmentation results for \method (Reptile) and nnU-Net in Fig.~\ref{fig:qualtiative_25class}.}

\resp{Finally, \method(MAML) and \method(Reptile) achieve average GDSC scores of $0.91$ and $\text{HD95}$ scores of $1.13$ and $1.09$ on 3D brain MRI segmentation (Table~\ref{tab:results_main}), slightly trailing U-Net baselines with GDSC scores $\geq 0.95$ and HD95 scores $\leq 1.00$. Notably, \method significantly outperforms NISF, an INR only baseline. We show a qualitative sample 3D result in Fig.~\ref{fig:mri3d}.}

\begin{figure}
    \centering
    \includegraphics[width=0.95\linewidth]{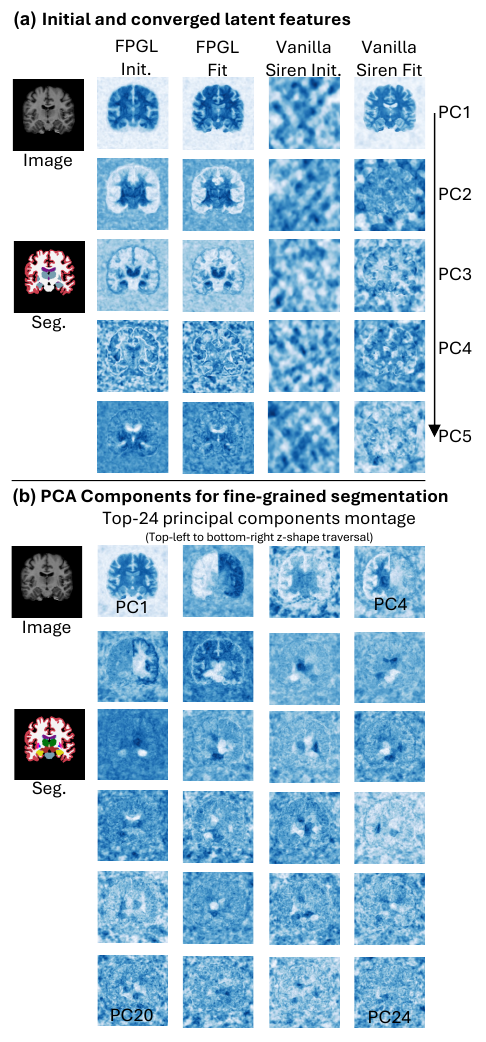}
    \caption{\textbf{Principal component analysis (PCA) visualization of \method's learned features on the OASIS brain MRI dataset.} (a) Top 5 principal components from the penultimate layer of \method trained for 5-class segmentation. Initialized and converged features show strong semantic alignment to the underlying segmentation unlike a vanilla SIREN INR's seemingly random features. (b) Principal components of the penultimate layer's features for the 25-class segmentation task. Both large and small semantic regions separate into distinct subspaces.}
    \label{fig:pca}
\end{figure}

\subsection{2D Abdomen CT Segmentation}
Table~\ref{tab:sparsect_comprehensive} shows that \method achieves an average GDSC of $0.8$ on direct (image-based) CT segmentation; however, it is significantly outperformed by the baseline U-Net~\cite{buda2019association}, which achieves an average GDSC of $0.93$. Interestingly, \method performs strikingly similar when performing direct (image) segmentation and sparse (sinogram-based) segmentation, achieving average GDSCs of $0.8$ for both cases. Additionally, the performance on the liver improves significantly when moving from the 3-class to 2-class case, suggesting that the inclusion of the kidney yields additional structural ambiguity. Finally, we found that extracting intermediate features from the early \mbox{$\ell=2$} layer yielded the best downstream segmentation scores (see Sec.~\ref{sec:ablations}.).

\resp{Furthermore, nnU-Net baselines for image-only CT segmentation yield significantly better GDSC scores ($>0.93$) and $\text{HD95}\approx 4$ which is significantly lower than \method's $\text{HD95}\approx 34$ and PyTorch U-Net's~\cite{buda2019association} $\text{HD95}\approx 13$. We discuss the discrepancy in CT performance between \method and U-Nets in detail in Section~\ref{sec:limitation_misalignment}.}

\begin{table*}[h]
    \centering
    \caption{\textbf{Quantitative performance of \method and baseline models for 2D CT Inverse and Image Segmentation.} Generalized Dice scores (GDSC), class-wise Dice score coefficient (DSC) \resp{and HD95 (95th percentile of Hausdorff distance in pixels),}  show that \method is easily extensible to inverse settings such as Inverse CT reconstruction and achieves similar performance to Image segmentation.}
    \label{tab:sparsect_comprehensive}
    \begin{adjustbox}{max width=\textwidth}
    \begin{tabular}{cccccccccc}
    \toprule
        \multirow{2}{*}{Task} & \multirow{2}{*}{\shortstack{Num\\classes}} & \multirow{2}{*}{Method} & \multirow{2}{*}{Proj.} & \multicolumn{3}{c}{Classwise DSC$\uparrow$} & \multirow{2}{*}{GDSC $\uparrow$} &  \multirow{2}{*}{HD95$\downarrow$} & \multirow{2}{*}{\shortstack{Num\\Params.}} \\
        \cmidrule{5-7}
        & & & & Background & Liver & Kidney & & & \\
    \midrule
    \multirow{6}{*}{Inv. CT} & \multirow{3}{*}{2} & \multirow{3}{*}{\method} & 20 & $0.99 \pm 0.01$ & $0.90 \pm 0.05$ & -- & $0.94 \pm 0.03$ & \resp{$12.58 \pm 8.13$} & 396K \\
    & & & 80 & $0.99 \pm 0.01$ & $0.90 \pm 0.04$ & -- & $0.95 \pm 0.02$ & \resp{$10.94 \pm 6.16$} & 396K \\
    & & & 180 & $0.99 \pm 0.01$ & $0.90 \pm 0.05$ & -- & $0.95 \pm 0.02$ & \resp{$12.08 \pm 6.35$} & 396K \\
    \cmidrule{2-9}
    & \multirow{3}{*}{3} & \multirow{3}{*}{\method} & 20 & $0.99 \pm 0.01$ & $0.78 \pm 0.15$ & $0.65 \pm 0.20$ & $0.80 \pm 0.10$ & \resp{$18.42 \pm 11.00$} & 396K \\
    & & & 80 & $0.99 \pm 0.01$ & $0.79 \pm 0.14$ & $0.65 \pm 0.20$ & $0.81 \pm 0.10$ & \resp{$18.21 \pm 11.78$} & 396K \\
    & & & 180 & $0.99 \pm 0.01$ & $0.78 \pm 0.14$ & $0.64 \pm 0.20$ & $0.80 \pm 0.10$ & \resp{$19.71 \pm 11.49$} & 396K \\
    \midrule
    \multirow{3}{*}{Image CT} & \multirow{3}{*}{3} & \method & - & $0.98 \pm 0.01$ & $0.75 \pm 0.17$ & $0.63 \pm 0.23$ & $0.80 \pm 0.09$ & \resp{$34.55 \pm 13.87$} & 99K \\    
     &  & U-Net~\cite{buda2019association} & - & $0.99 \pm 0.01$ & $0.91 \pm 0.16$ & $0.87 \pm 0.19$ & $0.93 \pm 0.07$ & \resp{$13.3\pm6.64$} & 7.7M\\
     &  & U-Net~\cite{buda2019association} (no augment) & - & $0.99 \pm 0.01 $ & $0.95 \pm 0.05 $ & $0.84 \pm 0.21$ & $0.93 \pm 0.06$ & \resp{$9.89 \pm 3.67$} & 7.7M\\
     &  & \resp{nn-Unet~\cite{nnunet}} & - & \resp{$1.00 \pm 0.00$}  & \resp{$0.97 \pm 0.04$} & \resp{$0.94 \pm 0.10$} & \resp{$0.97 \pm 0.02$} & \resp{$4.11 \pm 5.99$} & \resp{20.6M}\\
     &  & \resp{nn-Unet~\cite{nnunet} (Parameter matched)} & - & \resp{$1.00 \pm 0.00$} & \resp{$0.96 \pm 0.10$} & \resp{$0.92 \pm 0.15$} & \resp{$0.96 \pm 0.04$} & \resp{$4.29 \pm 5.40$} & \resp{100K}\\
    \bottomrule
    \end{tabular}
    \end{adjustbox}
\end{table*}

\resp{
\subsection{Sensitivity of \method to Input Misalignment}\label{sec:results_orientation_misalignment}}
\resp{To evaluate \method's sensitivity to misaligned inputs, we apply random rotations within $[-15^\circ, +15^\circ]$ and translations within $[-15\text{px}, +15\text{px}]$ to input images for 5- and 25-class 2D OASIS MRI data. Table~\ref{tab:orientation_sensitivity} reports GDSC and HD95 for three conditions: unaligned inputs, inputs aligned to a single training scan using rigid-body registration via AntsPy~\cite{antspy}, and pre-aligned OASIS scans.}

\resp{Without alignment, \method yields poor performance on misaligned data, achieving $\text{GDSC}=0.79$, $\text{HD95}=8.93$ for 5 class 2D segmentation and $\text{GDSC}=0.51$,  $\text{HD95}=11.99$ for 25-class segmentation. Notably, aligning scans to a single template image immediately yields a $GDSC=0.9$ with $\text{HD95}=2.38$ and $\text{GDSC}=0.80$, $\text{HD95}=2.75$, a $14\%$ improvement for 5 class and $60\%$ improvement for 25 class, nearly matching the performance achieved with standard OASIS-aligned data ($\text{GDSC}=0.93,\text{HD95}=1.71$).}

\begin{table*}
    \centering
    \caption{\resp{\textbf{Orientation sensitivity for OASIS MRI segmentation.} Models are evaluated under orientation misalignment (random rotation $[-15^\circ,+15^\circ]$ and translation $[-15,+15]$ px), after alignment to a fixed single-image template, and on the pre-aligned OASIS-ALIGNED data. Values are mean $\pm$ std. Following a simple alignment, \method segments 5 and 25 class MRI scans well, achieving strong Dice and HD95 scores.}}
    \label{tab:orientation_sensitivity}
    \begin{adjustbox}{width=\textwidth}
    \begin{tabular}{ccccccc}
    \toprule
    \multirow{2}{*}{\resp{Task}}
      & \multicolumn{2}{c}{\resp{With orientation misalignment}}
      & \multicolumn{2}{c}{\resp{Align to a fixed template}}
      & \multicolumn{2}{c}{\resp{OASIS aligned}} \\
    \cmidrule(lr){2-3} \cmidrule(lr){4-5} \cmidrule(lr){6-7}
      & \resp{GDSC } & \resp{HD95 }
      & \resp{GDSC } & \resp{HD95 }
      & \resp{GDSC } & \resp{HD95 } \\
    \midrule
    \resp{5 class 2D segmentation}
      & \resp{$0.79 \pm 0.07$} & \resp{$8.93 \pm 4.05$}
      & \resp{$0.90 \pm 0.02$ ($14\% \uparrow$}) & \resp{$2.38 \pm 1.47$}
      & \resp{$0.93 \pm 0.01$} & \resp{$1.71 \pm 0.77$} \\
    \resp{25 class 2D segmentation}
      & \resp{$0.51 \pm 0.18$} & \resp{$11.99 \pm 6.83$}
      & \resp{$0.80 \pm 0.04$ ($60\% \uparrow$)} & \resp{$2.75 \pm 1.18$}
      & \resp{$0.85 \pm 0.04$} & \resp{$2.34 \pm 0.83$} \\
    \bottomrule
    \end{tabular}
    \end{adjustbox}
\end{table*}

\begin{table*}[t!]
\centering
\caption{\textbf{Ablation study on INR initialization strategies for 2D segmentation using 2D OASIS MRI 5-class data.} \method's approach of jointly learning initial INR and segmentation parameters outperforms random, fixed, and image-only meta-learning initialization strategies.}
\label{tab:init_ablation}
\begin{tabular}{ccccc}
\toprule
 Init. Strategy &  Random & Fixed & Meta-learn, Image Only & \method \\
\midrule
GDSC & $0.30 \pm 0.06$ & $0.53 \pm 0.1 $ & $0.81 \pm 0.03$ & $\mathbf{0.93 \pm 0.01}$\\
\bottomrule
\end{tabular}
\end{table*}

\subsection{Ablation Studies} \label{sec:ablations}
We conducted ablation studies to isolate the impact of our joint initialization strategy (Table~\ref{tab:init_ablation}) and to identify the optimal hidden feature layer $\ell$ for supplying inputs to the segmentation head (Table~\ref{tab:merged_ablation}). As reported in Table~\ref{tab:init_ablation}, jointly initializing the INR and segmentation parameters is critical for downstream performance. This joint strategy effectively forces the emergence of semantically aligned latent features (see Fig.~\ref{fig:pca}), significantly outperforming random, fixed, or image-only meta-learned initializations. Table~\ref{tab:merged_ablation} details the impact of layer selection on the Generalized Dice Similarity Coefficient (GDSC) across two distinct tasks: standard image-based segmentation (using 100 test samples from the OASIS-MRI 5-class dataset) and sinogram-based segmentation (using 10 images from AbdomenCT-1K). For direct image segmentation, the penultimate features yield the highest GDSC with the tightest standard deviation. Conversely, for sinogram-based segmentation, early features from layer $\ell=2$ capture the representations best suited for image-space segmentation. 

\resp{We also performed an ablation study on the \method architecture for 2D 25-class segmentation. Using a fixed number of Reptile inner steps $T_{\text{in}}=5$ and hidden layers $L=3$, we swept network widths across $\{128,256,512\}$. We found that \method with 512-width achieves a GDSC of $0.85 \pm 0.04$, 256-width achieves $0.84 \pm 0.04$, and 128-width achieves $0.83 \pm 0.03$. While our ablation evaluated a fixed depth and step count, more hyperparameter-efficient configurations may be discovered through an exhaustive grid search over all architectural parameters.}

\begin{table}[h]
    \centering
    \caption{\textbf{Ablation study on choice of intermediate features as input to \method's segmentation head.} We report segmentation performance (in GDSC) across different feature layers for two of the studied tasks: 5-class 2D OASIS MRI (image-based segmentation), and inverse CT reconstruction using AbdomenCT-1K ($180$ projections). We see that the optimal choice of features differs based on the task.}
    \label{tab:merged_ablation}
    \begin{tabular}{llc}
    \toprule
        \textbf{Task} & \textbf{Feature layer} & \textbf{GDSC} \\ 
    \midrule
        \multirow{4}{*}{Image fitting} 
        & \textbf{Penultimate layer} & $\mathbf{0.93 \pm 0.01}$ \\
        & \textbf{Fourth layer}      & $\mathbf{0.93 \pm 0.01}$ \\
        & Third layer       & $0.91 \pm 0.01$ \\
        & Second layer      & $0.88 \pm 0.01$ \\
    \midrule
        \multirow{6}{*}{Inverse CT} 
        & Penultimate       & $0.73 \pm 0.08$ \\
        & Fifth             & $0.77 \pm 0.06$ \\
        & Fourth            & $0.86 \pm 0.05$ \\
        & Third             & $0.88 \pm 0.03$ \\
        & \textbf{Second}   & $\mathbf{0.89 \pm 0.03}$ \\
        & First             & $0.85 \pm 0.04$ \\
    \bottomrule
    \end{tabular}
\end{table}

%% file: discussion.tex
\section{Discussion}
\label{sec:discussion}
This study introduces \method, a novel framework for medical image segmentation that meta-learns a shared semantic initialization by jointly fitting scans and their corresponding segmentation maps to an implicit neural representation (INR). This work significantly expands upon our preliminary MICCAI study~\cite{vyas2025fit} in several key dimensions. First, we generalized the framework to support both MAML~\cite{finn2017model} (second-order) and Reptile~\cite{nichol2018first} (first-order) meta-learning algorithms, while also introducing a forward operator $\mathcal{A}$ (e.g., a Radon transform) to enable segmentation directly from derived measurement domains. \resp{Second, we provide a proof-of-concept of \method on highly heterogeneous and less structurally aligned CT dataset, alongside an expanded suite of ablation studies related to initialization strategy, meta-optimizers, and alignment sensitivity for \method.}

As shown in Table~\ref{tab:results_main}, \method achieves GDSCs on par with baseline U-Net models~\cite{buda2019association} on the 2D and 3D OASIS-MRI datasets. These well-structured, spatially aligned datasets, free from severe visual outliers such as tumors, serve as an ideal testbed to highlight \method's baseline efficacy. Here, Reptile and MAML perform comparably. \resp{Interestingly, training the segmentation head $g(\cdot;\phi)$ with larger $T_{\text{fit}}$ improves segmentation quality, as when using \method(Reptile) for 3D Brain MRI segmentation (see Table~\ref{tab:results_main}). Increasing $T_{\text{fit}}=100$ to $T_{\text{fit}}=300$ increases GDSC from  $0.91$ to $0.92$.} Our results on the AbdomenCT-1K dataset (Table~\ref{tab:sparsect_comprehensive}), however, illuminate \method's current limitations. The framework significantly underperforms the U-Net baseline when jointly segmenting the liver and kidney, likely due to the dataset's high anatomical heterogeneity and lack of consistent spatial alignment. \method's learned features struggle to adequately separate the liver and kidney, warranting further investigation into how INRs process shared anatomical boundaries. Interestingly, \method's segmentation performance is remarkably similar whether fitting the fully reconstructed CT scans or their raw tomographic projections. This plateau suggests that the current architecture may not yet fully exploit all the spatial information inherent in the complete image grid. Furthermore, transitioning from a 2-class (background/liver) to a 3-class (background/liver/kidney) setup causes a significant drop in the liver's GDSC ($0.90$ to $0.79$).

While \method's architecture is straightforward, its success hinges on key design choices. Ablation studies in Table~\ref{tab:merged_ablation} demonstrate a clear task-dependent preference for feature extraction layers: standard forward image segmentation performs best using penultimate layer features, whereas the proof-of-concept CT inverse reconstruction task worked best using second-layer features. This aligns with INR literature showing that penultimate layers capture broadly shared cross-signal features during direct fitting~\cite{strainer}, while early layers encode the high-frequency details essential for inverse problems~\cite{ipc}. \resp{Meta-optimizer selection is similarly critical. For inverse CT reconstruction, using Reptile with more inner steps ($T_{\text{in}}=10$ vs. MAML's $T_{\text{in}}=2$) enables the INR to learn discernible features during inner-loop meta-training, yielding stable optimization and better segmentation. Moreover, \method(Reptile) achieves lower HD95 scores on 2D and 3D OASIS MRI segmentation than \method(MAML), indicating fewer boundary misclassifications. We attribute this to Reptile converging over more inner steps, allowing the initialization to better generalize to fine structural features that emerge later during test-time fitting.}

The joint learning of INR features across both measurement and segmentation modalities is a core contribution of \method, and unpacking the nature of these learned representations presents an exciting research direction. As an initial exploration, we visualized the principal components (PCA) of \method's initial and converged parameters (Fig.~\ref{fig:pca}). Figure~\ref{fig:pca}a contrasts \method against a vanilla SIREN INR on a 5-class OASIS-MRI test sample. While the vanilla SIREN yields seemingly random principal components, \method displays clearly emergent, semantically aligned regions. This trend persists even in the complex 25-class OASIS segmentation task, where distinct semantic structures remain clearly visible across the top 24 principal components (Fig.~\ref{fig:pca}b).

\resp{\subsection{Empirical Analysis of Test-Time Feature Drift}}
\resp{We analyzed how test-time features diverge from \method's initialization and its impact in relation to the number of fitting iterations $T_{\text{fit}}$.  To study this trade-off, we conducted an experiment on $N=100$ test images from the 5-class OASIS MRI dataset (see Supplementary Figure~\ref{fig:psnr_dice_fitting_tradeoff}). Using a segmentation head $g_\phi(\cdot)$ trained at $T_{\text{fit}}=100$, we allowed the INR to fit target images for up to $T_{\text{fit}}=10,000$ iterations while tracking reconstruction quality (PSNR in dB) and segmentation accuracy (GDSC) and report our findings below:}

\resp{\begin{itemize}
    \item \textbf{Optimal Alignment ($T_{\text{fit}}=100$):} Segmentation performance peaks at $T_{\text{fit}}=100$ (achieving a GDSC of $0.93 \pm 0.01$), matching the feature space on which the head $g_\phi$ was fine-tuned.
    \item \textbf{Moderate Drift ($T_{\text{fit}}=1,000$):} As signal reconstruction improves ($\text{PSNR} \approx 50\text{ dB}$), parameters begin drifting away from the meta-learned initialization subspace, causing GDSC to degrade slowly to $\approx 0.80$.
    \item \textbf{Severe Overfitting ($T_{\text{fit}}=10,000$):} Reconstruction quality reaches $\approx 70\text{ dB}$, but the feature representation prioritizes fitting high-frequency image noise over semantic structure, causing segmentation GDSC to drop rapidly to $\approx 0.40$.
\end{itemize}}

\resp{\subsection{Meta-Learning Complexity}\label{sec:maml_v_reptile}}

\resp{A key design choice in our meta-learning pipeline is between second-order optimization via MAML~\cite{finn2017model} and first-order parameter updates via Reptile~\cite{nichol2018first}. MAML unrolls all $T_{\text{in}}$ inner-loop optimization steps within the backpropagation graph. Consequently, its memory consumption scales linearly with $T_{\text{in}}$, causing higher-capacity 2D models and 3D setups to quickly hit Out-Of-Memory limits, as shown in Supplementary Figure~\ref{fig:reptile_v_maml}(top row). In contrast, Reptile updates the initialization directly toward converged inner parameters without retaining intermediate states, decoupling GPU memory overhead from inner step count. While both algorithms yield comparable convergence on the standard forward 2D segmentation tasks where few inner steps ($T_{\text{in}} = 2$) suffice, this computational difference becomes decisive for the CT reconstruction task. Such inverse problems inherently require extended inner-loop optimization ($T_{\text{in}} = 10$) to capture fine, high-frequency structural details. In this regime, MAML suffers from severe optimization instability and memory exhaustion. Conversely, Reptile optimizes smoothly throughout training (Supplementary Figure~\ref{fig:reptile_v_maml} (bottom row)) and achieves an $\approx 4\text{ dB}$ higher reconstruction PSNR at test time. Because accurate semantic decoding relies heavily on high-fidelity signal reconstruction, Reptile's optimization stability directly produces superior learned representations.}

\resp{\section{Limitations}}

\resp{\subsection{Clinical Viability}}
\label{sec:limitation_clinical}
\resp{While \method works well on the controlled OASIS MRI benchmark, its performance on the more uncurated, heterogeneous clinical data found in AbdomenCT-1K suggests that \method requires further development to match the clinical viability of state-of-the-art methods. In addition, as a proof-of-concept, our current CT experiments rely on simplified 2D slice selection and omit modeling of factors such as complex clinical CT physics and 3D volumetric consistency.} 

\resp{\subsection{Sensitivity to Misalignments}}
\label{sec:limitation_misalignment}

\resp{As highlighted by our orientation sensitivity analysis (Table~\ref{tab:orientation_sensitivity}) and the fundamental permutation symmetry of INRs (explained later in this section), unaligned inputs and arbitrary anatomical shifts also currently pose technical hurdles to clinical use.}

\resp{Despite its advantages for compact semantic encoding, \method currently exhibits a notable sensitivity to spatial misalignment (see results reported in Table~\ref{tab:orientation_sensitivity}. Introducing a random rotation of $[-15^\circ,15^\circ]$ and random translation of $[-15\text{px},15\text{px}]$ drops GDSC to $0.79$ for 5 class and $0.51$ for 25 class, while increasing HD95 to $8.93$ for 5 class and $11.99$ for 25 class. We find that simply aligning scans to a fixed template image, a common workflow in medical imaging, significantly improves GDSC scores by $15\%$ for the 5-class and $60\%$ for 25 classes, almost achieving the same performance as \method trained with well-aligned OASIS scans. However, this sensitivity is heavily amplified on uncurated datasets such as AbdomenCT-1K~\cite{ma2021abdomenct}, where \method achieves an average GDSC of $0.80$ compared to the U-Net's $>0.93$.}

\resp{This limitation stems from the fundamental \emph{permutation symmetry} of the design of INRs. Because an INR can parameterize the exact same continuous signal through numerous functionally equivalent arrangements of hidden neurons, learning spatially consistent semantic features across varying orientations introduces a heavy combinatorial burden during meta-optimization. By contrast, traditional architectures possess explicit structural inductive biases -- CNNs via translational-equivariance and Transformers via permutation-equivariant attention -- making them naturally robust to spatial variations and arbitrarily located structures (such as unaligned tumors or shifting organs). Overcoming this limitation of INRs via emerging permutation-equivariant neural representations~\cite{nfpermutation} presents an exciting research frontier, paving the way toward robust, general-purpose INR segmentation on uncurated clinical data.}

\resp{
\subsection{Signal Scale} 
\label{sec:limitation_scale}}

\resp{Our current implementation, demonstrates strong capabilities at smaller image resolutions: $192 \times 192$ for 2D Brain MRI scans and $80 \times 80 \times 100$ for 3D Brain MRI scans. Scaling to higher-resolution volumetric signals without incurring prohibitive computational costs will likely require incorporating hybrid grid- and hash-based multiresolution encodings, such as Instant-NGP~\cite{muller2022instant} and ACORN~\cite{acorn}, which are promising directions to scale \method gracefully. Furthermore, moving beyond fixed global activation function frequency hyperparameters ($\omega$) by dynamically learning layer-wise frequencies ($\omega$) or adopting complex Gabor- and wavelet-based activation functions such as WIRE~\cite{wire} offers a compelling route to further enhance both signal reconstruction fidelity and segmentation quality.}

%% file: conclusion.tex
\resp{\section{Conclusion}\label{sec:conclusion}}
\resp{In this work, we introduce \method, a novel paradigm for medical image segmentation that adapts implicit neural representations (INRs) by meta-learning a shared semantic initialization across 2D and 3D medical scans and label maps. By jointly learning these priors across a dataset, \method enables a pure coordinate-based INR to simultaneously reconstruct unseen target signals and decode per-pixel semantic labels, all while fine-tuning only on the target signal. On well-aligned 2D and 3D brain MRI datasets, our framework achieves accuracy on par with standard U-Net baselines. On the other hand, our findings on heterogeneous abdominal CT data reveal clear limitations, as \method underperforms traditional architectures due to an inherent sensitivity to spatial misalignments and anatomical variability. Furthermore, our current implementation remains limited to low-resolution and well-aligned input scans and controlled settings, underscoring the need for improved scaling mechanisms to achieve full clinical viability. Despite these current technical hurdles, the ability to perform semantic inference within continuous coordinate spaces opens compelling new avenues for non-gridded and inverse imaging tasks. For example, we present proof-of-concept results showing that \method can segment CT slices directly from indirect, sparse CT sinograms observations. Ultimately, by outlining both the compelling promise and present constraints of this approach, this study establishes key foundational steps toward advancing INR-based medical image segmentation.}

\section{Acknowledgments}
The authors acknowledge support from NIH award R01DE032051, ARPA-H award D24AC00296, NSF awards IIS-2107313 and EEC-1648449.

%% file: supplementary.tex
\appendix
{\twocolumn[
    \begin{center}
        \section*{\center{Supplementary Material} \\ FPGL: A Meta-Learned Implicit Neural Representation Framework for Medical Image Segmentation}
        {Kushal Vyas, Daniel Kim, Tucker Netherton, Ashok Veeraraghavan, Guha Balakrishnan}\\
    \end{center}

\textbf{We attach additional figures and plots below (please see subsequent pages).}
]}
\begin{figure*}[t!]
    \centering
    \includegraphics[width=\linewidth]{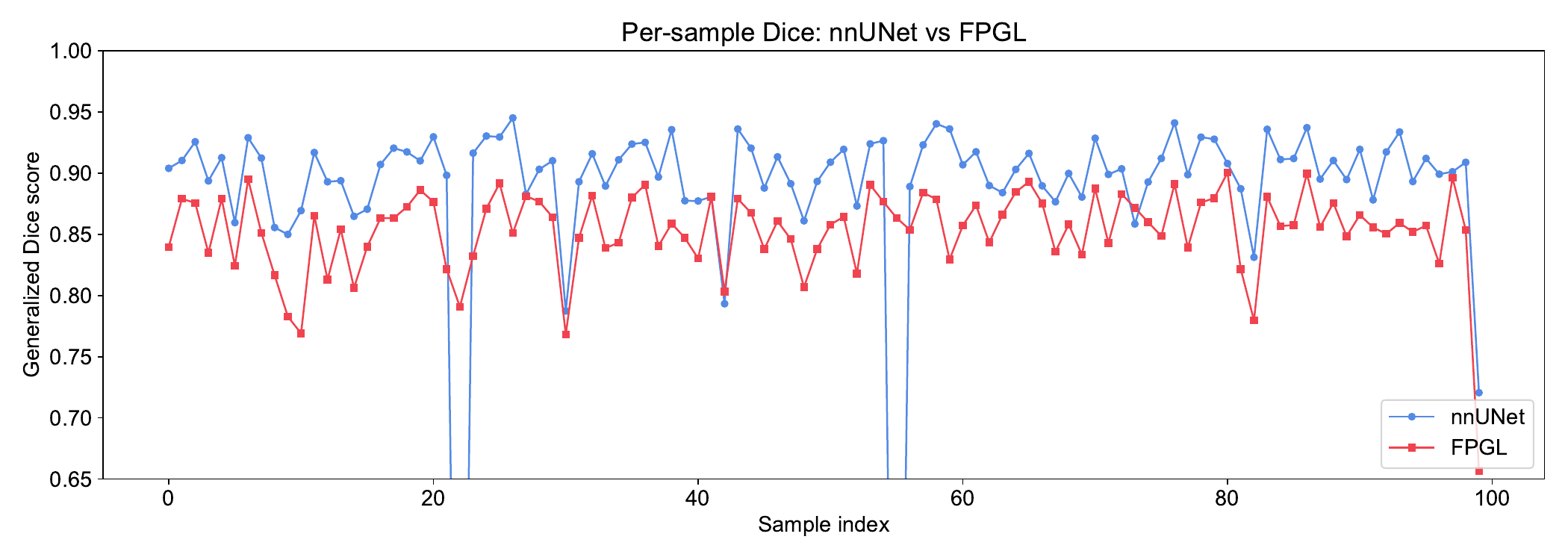}
    \caption{\resp{\textbf{Dice score trends across the OASIS MRI test set comparing \method and nnU-Net.} \method and nnU-Net follow virtually identical success and failure trajectories across individual patient volumes, indicating shared sensitivity to specific anatomical ambiguities despite their distinct architectures.}}
    \label{fig:dice_trend}
\end{figure*}

\begin{figure}
    \centering
    \includegraphics[width=\linewidth]{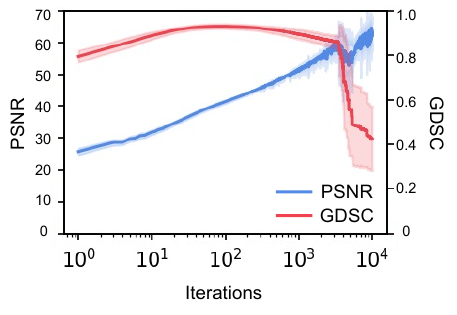}
    \caption{\resp{\textbf{Test-time reconstruction versus segmentation trade-off.} During test-time fitting of the INR to 100 test samples, we observe segmentation quality (GDSC) peaks at $T_{\text{fit}}=100$, matching the finetuning configuration of $g(\cdot;\phi)$. As test-time optimization ($T_{\text{fit}}$) progresses beyond 100 steps, the INR prioritizes signal reconstruction (achieving $\text{PSNR} > 50\text{ dB}$), causing segmentation performance to gradually deteriorate (GSDC$~\approx 0.8$) and eventually collapse near $T_{\text{fit}} = 10{,}000$.}}
    \label{fig:psnr_dice_fitting_tradeoff}
\end{figure}

\begin{figure*}[]
    \centering
    \includegraphics[width=\linewidth]{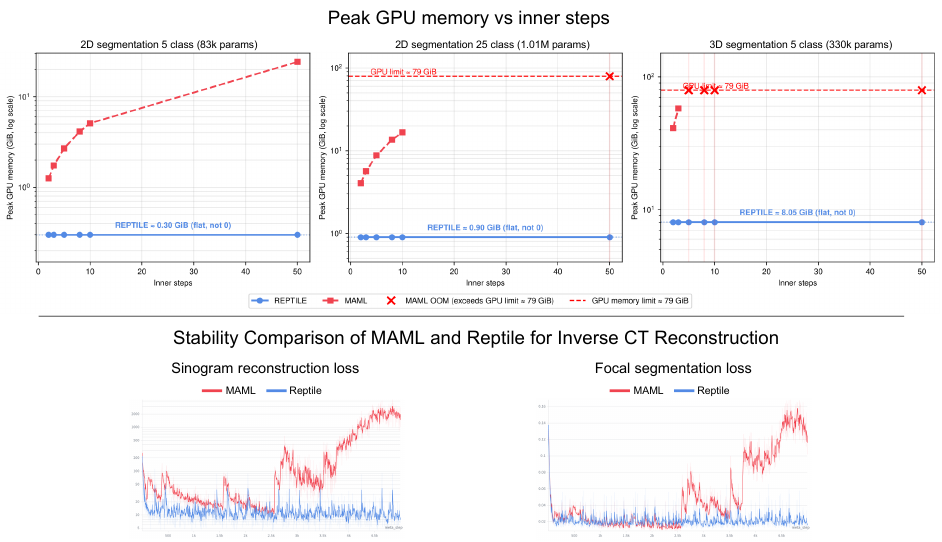}
    \caption{\resp{\textbf{Computational memory scaling and loss convergence trade-offs between MAML and Reptile meta-optimizers. Top:} Peak GPU memory vs. inner optimization steps $T_{\text{in}}$ across 2D/3D model sizes. \textbf{Bottom:} Optimization stability and loss convergence comparison between MAML and Reptile during joint inverse CT reconstruction and segmentation from 180 projections.}}
    \label{fig:reptile_v_maml}
\end{figure*}